\documentclass[11pt]{article}
\PassOptionsToPackage{table}{xcolor}
\usepackage[preprint]{acl}
\usepackage{times,latexsym}
\usepackage[T1]{fontenc}
\usepackage[utf8]{inputenc}
\usepackage{microtype,inconsolata}
\usepackage{fvextra}

\usepackage{amsmath,amsfonts,bm}

\def\eqref#1{equation~\ref{#1}}

\def\1{\bm{1}}

\DeclareMathAlphabet{\mathsfit}{\encodingdefault}{\sfdefault}{m}{sl}
\SetMathAlphabet{\mathsfit}{bold}{\encodingdefault}{\sfdefault}{bx}{n}

\usepackage{xurl}
\usepackage{graphicx}
\usepackage{booktabs}
\usepackage{tabularx}
\usepackage{multirow}
\usepackage{algorithm}
\usepackage[noend]{algpseudocode}

\definecolor{resultgain}{RGB}{0,120,75}
\definecolor{resultdrop}{RGB}{180,55,55}
\definecolor{resulttie}{RGB}{95,95,95}
\definecolor{tableheader}{RGB}{232,241,225}
\definecolor{tablebase}{RGB}{244,244,244}
\definecolor{tableours}{RGB}{228,239,250}
\newcommand{\filledtabletoprule}[1]{%
  \arrayrulecolor{black}\specialrule{\heavyrulewidth}{0pt}{0pt}
  \arrayrulecolor{#1}\specialrule{\belowrulesep}{0pt}{0pt}
  \arrayrulecolor{black}}
\newcommand{\filledtablemidrule}[2]{%
  \arrayrulecolor{#1}\specialrule{\aboverulesep}{0pt}{0pt}
  \arrayrulecolor{black}\specialrule{\lightrulewidth}{0pt}{0pt}
  \arrayrulecolor{#2}\specialrule{\belowrulesep}{0pt}{0pt}
  \arrayrulecolor{black}}
\newcommand{\filledtablebottomrule}[1]{%
  \arrayrulecolor{#1}\specialrule{\aboverulesep}{0pt}{0pt}
  \arrayrulecolor{black}\specialrule{\heavyrulewidth}{0pt}{0pt}}
\newcommand{\resultup}[1]{\nobreak\hspace{0.18em}{\scriptsize\textcolor{resultgain}{\ensuremath{\uparrow\!#1}}}}
\newcommand{\resultdown}[1]{\nobreak\hspace{0.18em}{\scriptsize\textcolor{resultdrop}{\ensuremath{\downarrow\!#1}}}}

\title{When to Use the Solution: Preserving Exploration in On-Policy Self-Distillation for Reasoning Models}

\author{
  Tairen Zhang\textsuperscript{1},
  Xueyi Zhang\textsuperscript{2},
  Siqi Cai\textsuperscript{3,*},
  Haizhou Li\textsuperscript{1,*}\\
  \textsuperscript{1}The Chinese University of Hong Kong, Shenzhen\\
  \textsuperscript{2}National University of Singapore\\ %
  \textsuperscript{3}Harbin Institute of Technology, Shenzhen\\
  \texttt{ztr8526@gmail.com} (Tairen Zhang)\\
  \textsuperscript{*}Corresponding authors
}

\begin{document}

\maketitle

\begin{abstract}
Does knowing solution always lead to better supervision for reasoning models? On-policy self-distillation (OPSD) uses a solution-conditioned copy of the model to provide dense supervision on student-generated trajectories. However, preferences formed with solution maybe not appropriate at every reasoning state, particularly when model is still exploring competing continuations.
Our experiments show that uniformly applying such supervision can degrade performance in thinking mode.
Our analysis further reveals that solution conditioning frequently changes unprivileged self-teacher's leading candidate at high-entropy \emph{fork states}, whereas the leading candidate is usually preserved at low-entropy \emph{lock states}.
These observations motivate adapting supervision source to the uncertainty of current reasoning state.
We therefore propose Fork-Sensitive On-Policy Self-Distillation (FS-OPSD), which separates the decision of \emph{when to use privileged supervision} from \emph{how to shape supervision targets}.
 Our method consists of two components: (1) \emph{Source selection} is proposed to mitigate exploration inhibition by selectively applying unprivileged self-teacher at forks and privileged self-teacher at locks.
(2) \emph{Target reshaping} is proposed to balance weights of selected source, ensuring supervision targets are appropriately distributed.
 Evaluation across five thinking models and three mathematical reasoning benchmarks shows gains in averaged avg@16 up to 8.26\% over vanilla OPSD and up to 2.36\% over corresponding base models.
\end{abstract}

\begin{figure*}[t]
    \centering
    \includegraphics[trim=0 10bp 0 6bp,clip,width=0.95\textwidth]{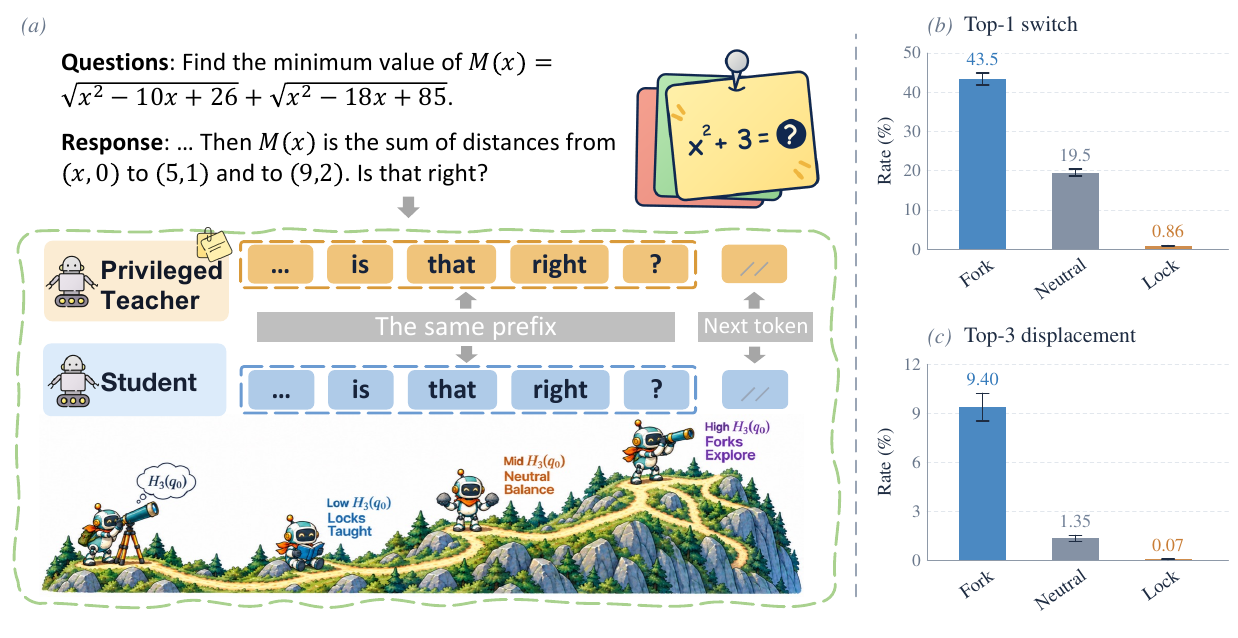}
    \caption{State-dependent effects of solution conditioning.
    (a) A reasoning example and the supervision principle.
    (b) Top-1 switching between \(q_0\) and \(q_z\).
    (c) Displacement of \(q_0\)'s top token from \(q_z\)'s top three.
    92,160 positions from the first 1,536 response tokens are analyzed.
    }
    \label{fig:state-dependent-effects}
\end{figure*}

\section{Introduction}

Advances in LLMs have shown that CoT reasoning can substantially improve performance on complex tasks by enabling models to decompose problems, explore alternatives, and revise decisions before answering \citep{wei2022chain,deepseekai2025deepseekr1,muennighoff2025s1,snell2025scaling}.
However, translating these capabilities into reliable gains through post-training remains challenging.
For instance, off-policy distillation suffers a mismatch between training and inference because it trains student on trajectories different from those encountered at inference time \citep{kim2016sequence,agarwal2024onpolicy}.
Reinforcement learning is hard to assign credit to individual tokens and resulting in unstable training for its sparse rewards. 
On-policy distillation addresses these challenges by training on the student's own trajectories and providing token-level supervision from a teacher at the states the student actually visits.
Building on this idea, on-policy self-distillation (OPSD) uses a privileged copy of the same model, typically supplied with a worked solution, to transform task-level supervision into dense targets \citep{zhao2026selfdistilled,shenfeld2026continual,he2026selfdistillationzero}.

However, vanilla OPSD does not reliably improve thinking models.
Both recent work \citep{kim2026degrade,kaur2026rethinking,shen2026purified,peng2026thinkingcollapse} and our experiments find that vanilla OPSD mostly reduce reasoning performance.
Typically, vanilla OPSD uses the solution-conditioned distribution as the supervision target at every student-visited state. 
This can inhibit exploration of alternative paths, while thinking models rely on trajectories of exploration, verification, and self-correction \citep{gandhi2025cognitive,venhoff2025understanding}.
As a result, the performance is degraded.
This raises the question: \emph{which token positions should privileged information be applied to?}

To examine this, we compare two distributions from the same self-teacher at each student-generated prefix, namely (1) \(q_0\), conditioned only on the problem and prefix, and (2) \(q_z\), which additionally receives the supplied solution.
The top-three entropy of \(q_0\) measures competition among the leading candidates.
Inspired by \citet{zhang2026embarrassingly}, we call states with competing candidates \emph{forks}, those with a dominant candidate \emph{locks}, and those with intermediate levels of uncertainty \emph{neutral}, as illustrated in Figure~\ref{fig:state-dependent-effects} (a).
Our analysis of 60 Qwen3-4B thinking rollouts reveals a state-dependent pattern (Section~\ref{sec:state-dependent-effects}, Figure~\ref{fig:state-dependent-effects} (b) and (c)).
At forks, solution conditioning frequently changes \(q_0\)'s leading candidate (\(43.5\%\)) and can push it outside \(q_z\)'s top three.
At neutral, switching is less frequent (\(19.5\%\)) but remains far more common than at locks.
At locks, the leading candidate is usually preserved (\(0.86\%\)), while relative candidate weights can still change.

\begin{figure*}[t]
    \centering
    \includegraphics[width=0.79\textwidth]{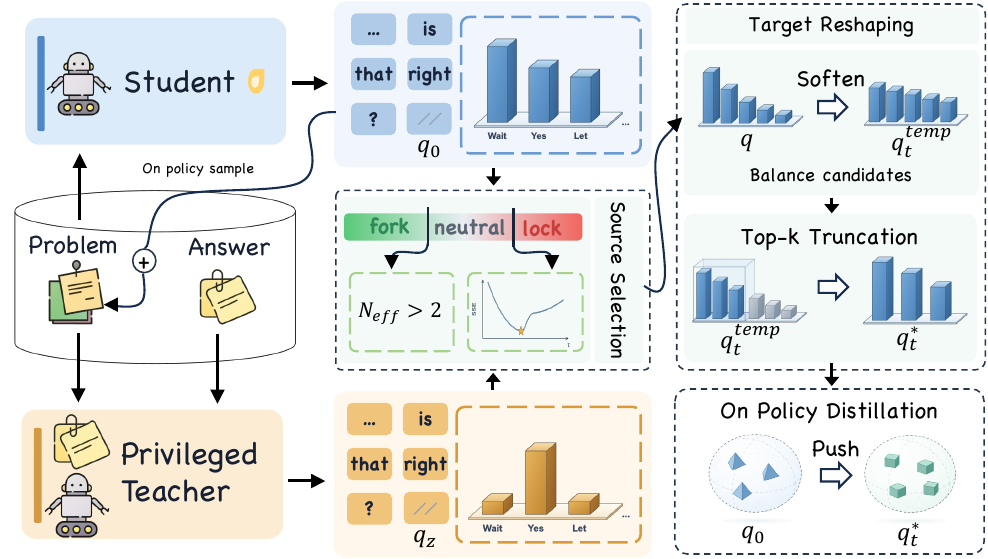}
    \caption{Overview of FS-OPSD.
    Prefixes are scored by an unprivileged and a solution-conditioned self-teacher.
    \(H_3(q_0)\) selects \(q_0\) at fork and neutral states and \(q_z\) at locks.
    Fork-specific softening and top-\(k\) truncation construct the target for the on-policy update.
    The distributions are schematic.}
    \label{fig:fs-opsd-overview}
\end{figure*}

Building on this, we propose Fork-Sensitive On-Policy Self-Distillation (FS-OPSD).
The core idea is to adapt supervision source based on the uncertainty of current reasoning state.
Our method consists of two components: (1) \emph{Source selection}, which retains \(q_0\) at fork and neutral states and admits \(q_z\) at locks, and (2) \emph{Target reshaping}, which balances candidate weights and restricts support. The overview of our method is in Figure~\ref{fig:fs-opsd-overview}.
\emph{Source selection} is proposed to mitigate exploration inhibition from applying solution-conditioned supervision everywhere.
Specifically, we retain \(q_0\) at forks and neutral.
At locks, \(q_z\) is admitted for solution-conditioned reweighting due to the low rate of leading-candidate changes.
\emph{Target reshaping} is proposed to control candidate weights.
To this end, fork targets are softened to balance competing candidates.
Then, top-\(k\) truncation and renormalization are applied to limit tail mass by restricting each target to its source's leading candidates.
To demonstrate the effectiveness of FS-OPSD, we evaluate it on 5 thinking models and 3 mathematical reasoning benchmarks.
FS-OPSD's averaged accuracy improves by up to 8.26\% over vanilla OPSD and up to 2.36\% over base models.
Our contributions are summarized as follows:
\begin{itemize}
    \item To mitigate thinking collapse in vanilla OPSD, we adapt distillation targets to uncertainty-defined reasoning states. This design selectively applies solution-conditioned supervision to guide reasoning while preserving exploration.
    \item We introduce FS-OPSD which consists of two components: (1) \emph{Source selection} for mitigating exploration inhibition, and (2) \emph{Target reshaping} for controlling candidate weights and limiting support for better performance.
    \item We evaluate FS-OPSD on 5 thinking models and 3 mathematical reasoning benchmarks, achieving up to 8.26\% absolute avg@16 gains over vanilla OPSD and up to 2.36\% over base models.
\end{itemize}

\section{Related Work}
\label{sec:related-work}

\textbf{Post-Training for Reasoning Models.}\quad
Chain-of-thought (CoT) improves problem solving by enabling models to explore alternative paths \mbox{\citep{wei2022chain,wang2023selfconsistency}}.
However, the benefits are not always preserved during post-training.
For instance,
\citep{wu2025reasonke} shows that sparse reinforcement learning can degrade intermediate reasoning despite improving final accuracy.
\citet{muennighoff2025s1} uses budget forcing to extend reasoning length.
\citet{peng2025overthinking} reduces redundant self-doubt by prompting models to assess question before answering.
However, they do not address the risk that uniformly applied privileged supervision may suppress useful reasoning.
We investigate this problem in on-policy self-distillation by examining whether solution-conditioned supervision should guide every position, and use privileged signals selectively to preserve exploration.

\textbf{On-policy distillation.}\quad On-policy distillation trains students on its own trajectories, eliminating the mismatch between training and inference \citep{agarwal2024onpolicy}.
Although exposure bias is avoided, recent work show that OPD does not guarantee positive gains.
\citet{li2026rethinking} identifies compatible thinking patterns and new capabilities as important conditions.
\citet{kim2026degrade} associates self-distillation degradation with suppression of uncertainty expression.
\citet{kaur2026rethinking} shows that privileged context can reverse gains of OPD on thinking models.
These findings indicate that matching the student's visited states does not by itself make privileged supervision appropriate throughout a trajectory.
Our analysis moves beyond mismatch and shows that solution conditioning can disproportionately change candidate preferences.
We address this issue through selectively using privileged supervision.

\textbf{Token-level supervision and position selection.}\quad
\citet{lin2025critical} identify critical tokens and use token-level estimation to improve preference optimization.
\citet{wang2025beyond} restrict RL updates to high-entropy tokens, achieving better performance than all tokens.
In OPSD, \citet{kaur2026rethinking} link privileged-context degradation to suppressed self-correction signals, but do not translate these diagnostics into a rule for selecting supervision sources.
\citet{shen2026purified} propose Purified OPSD, which uses a reference-only teacher to isolate a reference-induced component and constructs PMI-based targets to reduce reference-specific shortcuts.
\citet{peng2026thinkingcollapse} introduce AD-OPSD, which combines student entropy with sampled-token disagreement to adaptively blend privileged targets with a frozen base prior, mitigating thinking collapse.
However, their corrected or blended targets can still reorder competing continuations, potentially discouraging exploration.
We therefore treat whether to use privileged information as a separate decision from target reshaping.

\section{Fork-Sensitive On-Policy Self-Distillation}
\label{sec:method}
\label{sec:diagnosis}

To mitigate reasoning degradation, we propose Fork-Sensitive On-Policy Self-Distillation \mbox{(FS-OPSD)}, which adapts the supervision source to the uncertainty of student-visited state (Figure~\ref{fig:fs-opsd-overview}). FS-OPSD consists of two components: (1) \emph{Source selection} and (2) \emph{Target reshaping}.

\subsection{Preliminaries}
\label{sec:opsd-formulation}

We first formalize OPSD and notation.
Let \(\mathcal{D}=\{(x,z)\}\) denote a training set. \(x\) is a problem and \(z\) is the solution.
At each update, the current student policy \(p_\theta\) samples an on-policy reasoning trajectory \(y=(y_1,\ldots,y_T)\sim p_\theta(\cdot\mid x)\).
The prefix generated before token \(t\) defines a student-visited state
\begin{equation}
    s_t = (x,y_{<t}).
    \label{eq:student-state}
\end{equation}
In OPSD, the student and teacher share the same model \(p_{\theta}\), while teacher receives solution \(z\) as privileged information. 
To distinguish teacher and student, we denote self-teacher model as \(p_{\bar\theta}\), which is initialized from the same checkpoint as the student and remains frozen during training.
For every token \(v\), we define
\begin{alignat}{2}
    &q_0(v\mid s_t)
    &&\equiv p_{\bar\theta}(v\mid x,y_{<t}),
    \label{eq:q0-definition}\\
    &q_z(v\mid s_t,z)
    &&\equiv p_{\bar\theta}(v\mid x,z,y_{<t}).
    \label{eq:qz-definition}
\end{alignat}

Vanilla OPSD treats \(q_z\) as the distillation target everywhere \citep{zhao2026selfdistilled,he2026selfdistillationzero}.
Using a token-level divergence \(D\) and the stop-gradient operator \(\operatorname{sg}[\cdot]\), its objective is
\begin{equation}
    \begin{aligned}
        &\mathcal{L}_{\mathrm{OPSD}}(\theta)
        = \mathbb{E}_{(x,z)\sim\mathcal{D},\,y\sim p_\theta(\cdot\mid x)}\\
        &\quad\left[
            \frac{1}{T}\sum_{t=1}^{T}
            D\!\left(
                \operatorname{sg}\!\left[q_z(\cdot\mid s_t,z)\right]
                \,\middle\|\,
                p_\theta(\cdot\mid s_t)
            \right)
        \right].
    \end{aligned}
    \label{eq:vanilla-opsd}
\end{equation}
\subsection{Uncertainty-Defined Reasoning States}
\label{sec:state-partition}
\label{sec:state-dependent-effects}
\label{sec:uniform-target-failure}

Prior studies find that particular token choices can strongly affect downstream outcomes \citep{bigelow2025forking,lin2025critical}, and associate high-entropy regions with branching and exploratory reasoning \citep{wang2025beyond,cheng2026exploration}.
We characterize this local uncertainty through competition among the leading candidates under \(q_0\).
Let \(\mathcal{V}^{(3)}_t\) contain the three tokens with the highest probability under \(q_0(\cdot\mid s_t)\).
We renormalize their probability mass and compute the top-three entropy using natural logarithms:
\begin{equation}
    \begin{aligned}
        \widetilde{q}_0(v\mid s_t)
        &=
        \frac{q_0(v\mid s_t)}
        {\sum_{u\in\mathcal{V}^{(3)}_t}q_0(u\mid s_t)},\;
        v\in\mathcal{V}^{(3)}_t;\\
        H_3(q_0)
        &=
        -\sum_{v\in\mathcal{V}^{(3)}_t}
        \widetilde{q}_0(v\mid s_t)
        \ln \widetilde{q}_0(v\mid s_t).
    \end{aligned}
    \label{eq:top3-entropy}
\end{equation}
This statistic focuses on the leading candidates while reducing sensitivity to the diffuse low-probability tail.
We distinguish \emph{fork} states with competing candidates, \emph{lock} states with concentrated preferences, and an intermediate \emph{neutral} regime:
\begin{equation}
    r(s_t)=
    \begin{cases}
        \mathrm{fork},    & H_3(q_0)\ge \tau_{\mathrm{fork}},\\
        \mathrm{neutral}, & \tau_{\mathrm{lock}}<H_3(q_0)<\tau_{\mathrm{fork}},\\
        \mathrm{lock},    & H_3(q_0)\le \tau_{\mathrm{lock}}.
    \end{cases}
    \label{eq:state-partition}
\end{equation}
Section~\ref{sec:regime-aware-selection} specifies these thresholds and their selection rationale.
We then compare \(q_0\) and \(q_z\) on identical prefixes to measure how solution conditioning changes these candidate preferences.
Let \(a_t^0=\operatorname*{arg\,max}_v q_0(v\mid s_t)\) be the unprivileged teacher's preferred next token, and let \(\mathcal{V}^{(3)}_{z,t}\) contain top three tokens under \(q_z\).
We define two complementary indicators:
\begin{align}
    I_t^{\mathrm{switch}}
    &= \mathbf{1}\!\left[
        \operatorname*{arg\,max}_{v}q_z(v\mid s_t,z)\neq a_t^0
    \right],
    \label{eq:top1-switch}\\
    I_t^{\mathrm{drop}}
    &= \mathbf{1}\!\left[
        a_t^0\notin\mathcal{V}^{(3)}_{z,t}
    \right].
    \label{eq:top3-displacement}
\end{align}
\emph{Switch} records a change in the preferred token; \emph{drop} captures the stronger displacement of that token outside the privileged teacher's top three.
We analyze 60 Qwen3-4B thinking rollouts from OpenMathReasoning, using the first 1,536 response tokens of each rollout for 92,160 matched-prefix positions and reporting prompt-level means within each regime.
Figure~\ref{fig:state-dependent-effects} shows a clear gradient: \emph{switch} falls from \(43.5\%\) at forks to \(19.5\%\) at neutral states and \(0.86\%\) at locks, while \emph{drop} falls from \(9.40\%\) to \(1.35\%\) and \(0.07\%\).
We complement these statistics with a case study comparing reasoning continuations under \(q_0\) and \(q_z\) (Details are in Appendix~\ref{app:matched-prefix-case}).
These observations identify where solution access most strongly changes local supervision targets which can inhibit exploration and motivate conditioning source selection on solution-free uncertainty.

\subsection{Source Selection}
\label{sec:regime-aware-selection}

Solution-conditioned preferences at unresolved states can downweight continuations through which the student would otherwise explore, verify, or revise its reasoning.
This motivates retaining \(q_0\) at fork and neutral states, while admitting \(q_z\) at locks.
We implement this with a \mbox{binary privilege gate}:
\begin{align}
    \beta_t &= \mathbf{1}\!\left[H_3(q_0)\le\tau_{\mathrm{lock}}\right],
    \label{eq:privilege-gate}\\
    q_t^{\mathrm{src}}(v)
    &= (1-\beta_t)q_0(v\mid s_t)+\beta_t q_z(v\mid s_t,z).
    \label{eq:regime-source-target}
\end{align}

\emph{Fork.}
We require fork states to have more than two effective candidates, which means that \(N_{\mathrm{eff}}=\exp(H_3(q_0))>2\).
We set \(\tau_{\mathrm{fork}}=0.75\), slightly above the corresponding entropy boundary \(\ln 2\) for stricter decision. The detailed derivation is given in Appendix~\ref{app:fork-threshold}.

\begin{figure}[!htb]
    \centering
    \includegraphics[trim=0 3bp 0 3bp,clip,width=\linewidth]{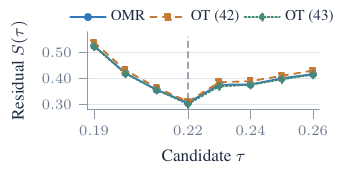}
    \caption{Calibration of the lock threshold.}
    \label{fig:lock-calibration}
\end{figure}

\emph{Lock.}
Let \(p=\widetilde q_0(a_t^0\mid s_t)\) be the leading probability within the renormalized top-three distribution.
Then, we adopt the log-odds criterion \(\ln[p/(1-p)]\ge3\), giving \(p\ge p^*=(1+e^{-3})^{-1}\approx0.9526\) (\citet{kass1995bayes}).
For fixed \(p\), splitting the residual mass equally maximizes entropy.
The resulting bound \(f(p)=h_{\mathrm b}(p)+(1-p)\ln2\), where \(h_{\mathrm b}\) is binary entropy, decreases for \(p>1/3\).
Hence,
\begin{equation}
    \begin{aligned}
        H_3(q_0)&\le f(p)\le f(p^*)\\
                &=h_{\mathrm b}(p^*)+(1-p^*)\ln2\\
                &\approx0.2237.
    \end{aligned}
    \label{eq:main-lock-entropy-bound}
\end{equation}
This yields a reference near \(0.22\) for the entropy gate.
Appendix~\ref{app:lock-threshold} gives the full derivation. 
After theoretical derivation, we calibrate this value by fitting a change point in leading-candidate concentration.
For each position \(i\), let \(h_i=H_3(q_0(\cdot\mid s_i))\) and \(c_i=\widetilde q_0(a_i^0\mid s_i)\) denoting the top-1 probability within the renormalized top-three distribution.
For each candidate \(\tau\), we fit a constant mean on either side, \(\bar c_L(\tau)\) and \(\bar c_R(\tau)\), and compute the residual sum of squares:
\begin{equation}
    S(\tau)=
    \sum_{i:h_i<\tau}\bigl(c_i-\bar c_L(\tau)\bigr)^2
    +\sum_{i:h_i\ge\tau}\bigl(c_i-\bar c_R(\tau)\bigr)^2.
    \label{eq:lock-calibration-sse}
\end{equation}
Figure~\ref{fig:lock-calibration} reports \(S(\tau)\) for three Qwen3-4B trace pools: OpenMathReasoning and two OpenThoughts samples (selection seeds 42 and 43), each with 60 prompts and up to 1,536 response tokens per prompt.
All three curves attain their minimum at \(\tau=0.22\), the same as our theoretical prediction.
As a result, we select \(\tau_{\mathrm{lock}}=0.22\) in our main experiments.

\subsection{Target Reshaping}
\label{sec:target-reshaping}

With the source fixed, we reshape its relative candidate weights and retained support \citep{zhang2026embarrassingly}.
At forks, softening reduces the dominance of the leading candidate to maintain competition among alternatives, which is beneficial for exploration.
We use temperature \(T_t=T_f=1.5\) at fork states and \(T_t=1\) at neutral and lock states:
\begin{equation}
    q_t^{\mathrm{temp}}(v)
    =\frac{q_t^{\mathrm{src}}(v)^{1/T_t}}
    {\sum_{u\in\mathcal V}q_t^{\mathrm{src}}(u)^{1/T_t}}.
    \label{eq:temperature-scaled-target}
\end{equation}
Temperature scaling preserves the selected source's candidate ranking, allowing fork softening to make alternatives more competitive while retaining \(q_0\)'s preferred next token.
For any two candidates \(u,v\), their log-probability ratio changes according to
\begin{equation}
    \log\frac{q_t^{\mathrm{temp}}(u)}{q_t^{\mathrm{temp}}(v)}
    =\frac{1}{T_t}\log\frac{q_t^{\mathrm{src}}(u)}{q_t^{\mathrm{src}}(v)}.
    \label{eq:temperature-preference-gap}
\end{equation}
Fork softening therefore narrows preference gaps, while \(T_t=1\) preserves the selected source's relative weights at neutral and lock states.
Appendix~\ref{sec:target-reshaping-properties} provides a detailed derivation.
This gives neutral states a distinct role: withholding privilege does not automatically trigger additional softening.

Because softening also redistributes mass toward the vocabulary tail, we restrict the target to its \(k\) leading candidates and renormalize.
Support restriction has been studied in decoding as desmoothing \citep{hewitt2022truncation} and in OPD as teacher-supported local distribution matching \citep{fu2026revisiting}.
Since temperature scaling preserves rankings, the retained set can be written as \(\mathcal K_t=\operatorname{TopK}(q_t^{\mathrm{src}},k)\).
The final target is
\begin{equation}
    q_t^\star(v)
    =\frac{q_t^{\mathrm{temp}}(v)\,\mathbf{1}[v\in\mathcal K_t]}
    {\sum_{u\in\mathcal K_t}q_t^{\mathrm{temp}}(u)}.
    \label{eq:final-fs-opsd-target}
\end{equation}
We fix \(k=20\) in all three regimes.
The resulting fork target balances weights within the retained candidate set, while neutral and lock targets preserve their sources' relative weights within that set.

\begin{algorithm}[!t]
\small
\caption{FS-OPSD}
\label{alg:fs-opsd}
\algrenewcommand\algorithmicindent{1em}
\begin{algorithmic}[1]
\Require Dataset \(\mathcal D=\{(x,z)\}\); model \(p_\theta\); \Statex divergence \( \emph{D} \) (e.g. JSD)
\State Initialize frozen teacher \(p_{\bar\theta}\) from \(p_\theta\);
    \Statex let \(p_S=p_\theta\) and \(p_T=p_{\bar\theta}\).
\For{each training iteration}
    \State Sample a minibatch \(\mathcal B\subset\mathcal D\)
    \ForAll{\((x,z)\in\mathcal B\)}
        \State Sample \(y\sim p_S(\cdot\mid x)\)
        \For{each token position \(t\)}
            \State \(q_0\gets p_T(\cdot\mid x,y_{<t}),\quad q_z\gets p_T(\cdot\mid x,z,y_{<t})\)
            \If{\(H_3(q_0)\ge\tau_{\mathrm{fork}}\)} \Comment{fork}
                \State \(q_t^{\mathrm{src}}\gets q_0,\quad T_t\gets T_f\)
            \ElsIf{\(H_3(q_0)>\tau_{\mathrm{lock}}\)} \Comment{neutral}
                \State \(q_t^{\mathrm{src}}\gets q_0,\quad T_t\gets1\)
            \Else \Comment{lock}
                \State \(q_t^{\mathrm{src}}\gets q_z,\quad T_t\gets1\)
            \EndIf
            \State Retain the top-\(k\) tokens of \(q_t^{\mathrm{src}}\) as \(\mathcal K_t\)
            \State \(\displaystyle q_t^\star(v)\gets\frac{q_t^{\mathrm{src}}(v)^{1/T_t}\,\mathbf1[v\in\mathcal K_t]}{\sum_{u\in\mathcal K_t}q_t^{\mathrm{src}}(u)^{1/T_t}}\)
        \EndFor
        \State Compute token-wise divergence
        \Statex\hspace{2em}\(\displaystyle\ell(x,z)\gets\frac{1}{|y|}\sum_{t=1}^{|y|}\emph{D}\!\left(\operatorname{sg}[q_t^\star]\,\|\,p_S(\cdot\mid x,y_{<t})\right)\)
    \EndFor
    \State Calculate loss
    \Statex\hspace{1em}\(\displaystyle\mathcal L(\theta)\gets\frac{1}{|\mathcal B|}\sum_{(x,z)\in\mathcal B}\ell(x,z)\) and update \(\theta\)
\EndFor
\end{algorithmic}
\end{algorithm}

\subsection{Objective and Training Procedure}
\label{sec:fs-opsd-objective}

FS-OPSD matches the current student to the stop-gradient target at every generated position:
\begin{equation}
    \begin{aligned}
        &\mathcal{L}_{\mathrm{FS\text{-}OPSD}}(\theta)
        =\mathbb{E}_{(x,z)\sim\mathcal D,\,y\sim p_\theta(\cdot\mid x)}\\
        &\quad\left[
            \frac{1}{T}\sum_{t=1}^{T}
            \operatorname{JSD}\!\left(
                \operatorname{sg}\!\left[q_t^\star\right]
                \,\middle\|\,
                p_\theta(\cdot\mid s_t)
            \right)
        \right],
    \end{aligned}
    \label{eq:fs-opsd-objective}
\end{equation}
where \(\operatorname{sg}[\cdot]\) stops gradients and \(\operatorname{JSD}\) is the symmetric Jensen--Shannon divergence.
For each sampled minibatch, generated tokens and teacher targets are treated as fixed; gradients are taken only through the student, and the teacher remains frozen.
Algorithm~\ref{alg:fs-opsd} summarizes the procedure.
The deployment policy requires only the problem.
The solution affects training through targets selected at lock states.

\section{Experiments}
\label{sec:experiments}

We conduct experiments to answer the following research questions:\\
\hspace*{1.5em}RQ 1:\enspace How does FS-OPSD compare with base model and vanilla OPSD?~(\S\ref{sec:main-results})\\
\hspace*{1.5em}RQ 2:\enspace Do our findings generalize to domains beyond mathematics?~(\S\ref{sec:science-results})\\
\hspace*{1.5em}RQ 3:\enspace Does retaining solution-free supervision at forks improve reasoning?~(\S\ref{sec:source-ablations})\\
\hspace*{1.5em}RQ 4:\enspace How does divergence (JSD, forward KL, or reverse KL) affect FS-OPSD?~(\S\ref{sec:divergence-ablations})\\
\hspace*{1.5em}RQ 5:\enspace How sensitive is FS-OPSD's performance to \(\tau_{\mathrm{lock}}\) and \(T_f\)?
~(\S\ref{sec:hyperparameter-sensitivity})

\subsection{Experimental Setup}
\label{sec:experimental-setup}

\textbf{Models and datasets.}
Our main experiments use five models from Qwen3 \citep{yang2025qwen3}, DeepSeek \citep{deepseekai2025deepseekr1}, and GLM \citep{zai2025glmz1} families.
We train on a fixed subset of 15,000 problems with worked solutions from \texttt{Openthoughts\_\allowbreak math\_\allowbreak filtered\_\allowbreak 30K} \citep{ashkchamp2025openthoughts}.

\textbf{Baselines and evaluation.}
We compare FS-OPSD with unmodified checkpoint (Base) and vanilla OPSD, which uses \(q_z\) at every position.
See Appendix~\ref{sec:opsd-variants} for comparisons with other OPSD variants on \mbox{Qwen3-4B}.
We report avg@16 in thinking mode on AIME~2024 \citep{huggingfaceh42025aime2024}, AIME~2025 \citep{zhang2025aime25}, and HMMT~2025 \citep{dekoninck2026matharena} (Appendix~\ref{sec:experimental-details}).

\begin{table*}[!t]
\centering
\small
\setlength{\tabcolsep}{5pt}
\setlength{\extrarowheight}{1pt}
\setlength{\aboverulesep}{0pt}
\setlength{\belowrulesep}{0pt}
\newcommand{\mainmodel}[1]{%
  \specialrule{\lightrulewidth}{0pt}{0pt}
  \multicolumn{9}{l}{\texttt{#1}} \\
  \specialrule{\lightrulewidth}{0pt}{0pt}}
\begin{tabularx}{\textwidth}{l*{4}{>{\centering\arraybackslash}X>{\color{black!75}}c}}
\toprule
\rowcolor{tableheader}
& \multicolumn{2}{c}{\textbf{AIME 2024}} & \multicolumn{2}{c}{\textbf{AIME 2025}} &
\multicolumn{2}{c}{\textbf{HMMT 2025}} & \multicolumn{2}{c}{\textbf{Average}} \\
\cmidrule(lr){2-3}\cmidrule(lr){4-5}\cmidrule(lr){6-7}\cmidrule(lr){8-9}
\rowcolor{tableheader}
\multirow{-2}{*}{\textbf{Method}} & Acc. & Tok. & Acc. & Tok. & Acc. & Tok. & Acc. & Tok. \\

\mainmodel{Qwen3-4B}
\rowcolor{tablebase}
Base & 72.08 & 15,005 & 64.38 & 18,525 & 42.50 & 19,392 & 59.65 & 17,641 \\
OPSD & 67.92\resultdown{4.16} & 10,539 & 55.42\resultdown{8.96} & 12,052 & 36.04\resultdown{6.46} & 13,463 & 53.13\resultdown{6.52} & 12,018 \\
\rowcolor{tableours}
\textbf{FS-OPSD (Ours)} & \textbf{74.58}\resultup{2.50} & 15,028 & \textbf{66.46}\resultup{2.08} & 17,794 & \textbf{43.13}\resultup{0.63} & 19,406 & \textbf{61.39}\resultup{1.74} & 17,409 \\

\mainmodel{Qwen3-8B}
\rowcolor{tablebase}
Base & 77.29 & 15,155 & 66.46 & 18,844 & 44.58 & 20,565 & 62.78 & 18,188 \\
OPSD & 71.67\resultdown{5.62} & 11,580 & 59.38\resultdown{7.08} & 14,207 & 37.29\resultdown{7.29} & 15,808 & 56.11\resultdown{6.67} & 13,865 \\
\rowcolor{tableours}
\textbf{FS-OPSD (Ours)} & \textbf{77.50}\resultup{0.21} & 14,991 & \textbf{66.88}\resultup{0.42} & 18,190 & \textbf{45.21}\resultup{0.63} & 20,776 & \textbf{63.19}\resultup{0.41} & 17,986 \\

\mainmodel{DS-R1-Distill-Qwen-7B}
\rowcolor{tablebase}
Base & 52.29 & 13,911 & 40.00 & 15,193 & 22.92 & 17,131 & 38.40 & 15,412 \\
OPSD & 55.00\resultup{2.71} & 10,316 & 34.38\resultdown{5.62} & 12,564 & 21.46\resultdown{1.46} & 13,178 & 36.94\resultdown{1.46} & 12,019 \\
\rowcolor{tableours}
\textbf{FS-OPSD (Ours)} & \textbf{55.21}\resultup{2.92} & 12,869 & \textbf{42.08}\resultup{2.08} & 14,268 & \textbf{25.00}\resultup{2.08} & 15,744 & \textbf{40.76}\resultup{2.36} & 14,294 \\

\mainmodel{DS-R1-Distill-Llama-8B}
\rowcolor{tablebase}
Base & 43.75 & 14,352 & 26.88 & 14,953 & 20.00 & 16,053 & 30.21 & 15,120 \\
OPSD & 43.13\resultdown{0.62} & 11,721 & 26.46\resultdown{0.42} & 12,963 & 18.96\resultdown{1.04} & 13,789 & 29.52\resultdown{0.69} & 12,824 \\
\rowcolor{tableours}
\textbf{FS-OPSD (Ours)} & \textbf{46.04}\resultup{2.29} & 13,657 & \textbf{30.63}\resultup{3.75} & 13,720 & \textbf{20.42}\resultup{0.42} & 14,971 & \textbf{32.36}\resultup{2.15} & 14,116 \\

\mainmodel{GLM-Z1-9B-0414}
\rowcolor{tablebase}
Base & 75.00 & 9,624 & 53.75 & 12,175 & 38.33 & 12,855 & 55.69 & 11,551 \\
OPSD & 68.75\resultdown{6.25} & 7,103 & 51.46\resultdown{2.29} & 8,272 & 34.58\resultdown{3.75} & 9,700 & 51.60\resultdown{4.09} & 8,358 \\
\rowcolor{tableours}
\textbf{FS-OPSD (Ours)} & \textbf{75.42}\resultup{0.42} & 8,965 & \textbf{56.67}\resultup{2.92} & 11,462 & \textbf{39.79}\resultup{1.46} & 12,534 & \textbf{57.29}\resultup{1.60} & 10,987 \\
\bottomrule
\end{tabularx}
\caption{Math results in thinking mode. Acc. is avg@16 (\%). Tok. is the mean token count per response after retokenization. Bold marks the best accuracy per model and column. Arrows show changes from Base. 
}
\label{tab:main-results}
\end{table*}

\begin{figure*}[!t]
    \centering
    \includegraphics[width=0.85\linewidth,trim=0 1.5bp 0 1bp,clip]{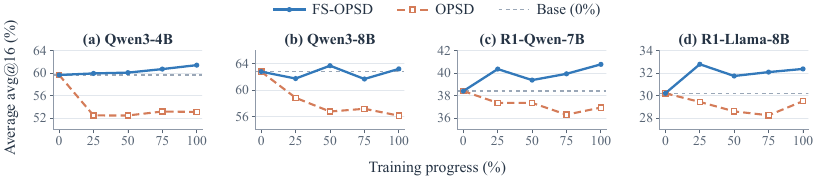}
    \caption{Training dynamics. Mean avg@16 across the three benchmarks.}
    \label{fig:training-dynamics}
\end{figure*}

\subsection{Main Results}
\label{sec:main-results}

Table~\ref{tab:main-results} presents the main results on five thinking models and three benchmarks.
We highlight three key findings below.

\textbf{(1) Standard OPSD does not reliably improve thinking models.}\quad
Consistent with the analysis in Section~\ref{sec:uniform-target-failure}, standard OPSD lowers average accuracy on all five models.
The results reveal that uniformly applying privileged supervision regardless of the student's state is unreliable even when the reference solution is correct.

\textbf{(2) FS-OPSD consistently improves average performance over the Base model.}\quad
FS-OPSD achieves better performance than Base on 15 of 15 model-benchmark pairs and improves the average for all five models.
The gains span Qwen3, DeepSeek-R1-Distill, and GLM-Z1, supporting generalization across architectures.

\textbf{(3) The gap between standard OPSD and FS-OPSD is large and consistent.}\quad
FS-OPSD beats standard OPSD on all 15 model-benchmark pairs, with gains of up to 8.26 points in average accuracy, supporting state-dependent rather than uniform privileged supervision.

\subsection{Generalization to Other Domains}
\label{sec:science-results}

To examine whether our findings generalize to other domains, we further conduct experiments on science and find that FS-OPSD's advantage remains.
We train \mbox{Qwen3-4B} on 10,000 MegaScience \citep{fan2026megascience} examples and evaluate trained models on GPQA-Diamond \citep{rein2024gpqa}, MMLU-Pro \citep{wang2024mmlupro} and UGPhysics \citep{xu2025ugphysics} (Appendix~\ref{sec:science}).
As shown in Table~\ref{tab:science}, vanilla OPSD underperforms Base while FS-OPSD outperforms vanilla OPSD and Base on average. These results suggest that thinking collapse under vanilla OPSD occurs in other domains and the benefits of state-dependent privileged supervision extend beyond mathematical reasoning.

\begin{table}[!t]
\centering
\small
\setlength{\tabcolsep}{4pt}
\renewcommand{\arraystretch}{1.0}
\begin{tabularx}{\linewidth}{Xrrr}
\filledtabletoprule{tableheader}
\rowcolor{tableheader}
\textbf{Evaluation} & \textbf{Base} & \textbf{OPSD} & \textbf{FS-OPSD} \\
\filledtablemidrule{tableheader}{tablebase}
\rowcolor{tablebase}
GPQA-Diamond & 54.32 & 53.88 & \textbf{55.18} \\
MMLU-Pro (math) & 88.82 & 86.68 & \textbf{89.93} \\
\rowcolor{tablebase}
MMLU-Pro (science) & 79.73 & 71.70 & \textbf{79.92} \\
UGPhysics & \textbf{24.00} & 12.68 & 22.68 \\
\filledtablemidrule{white}{tableours}
\rowcolor{tableours}
\textbf{Average} & 61.72 & 56.24 & \textbf{61.93} \\
\filledtablebottomrule{tableours}
\end{tabularx}
\caption{Qwen3-4B accuracy (\%) after MegaScience training. Avg@16 for GPQA-Diamond and avg@1 elsewhere. Bold marks row bests.}
\label{tab:science}
\end{table}

\subsection{Training Dynamics}
\label{sec:training-dynamics}

While Table~\ref{tab:main-results} reports final performance, Figure~\ref{fig:training-dynamics} traces performance throughout full training, contrasting degradation of vanilla OPSD with stability of FS-OPSD. \textbf{(1) The performance gap emerges early and persists.} FS-OPSD outperforms OPSD at every checkpoint across all four models in \mbox{Figure~\ref{fig:training-dynamics}}. OPSD falls below Base by 25\% of training and stays below it thereafter. \textbf{(2) FS-OPSD is robust to checkpoint selection.} Across all four models, almost all checkpoints stably outperform Base, indicating gains do not depend on selecting a favorable checkpoint.

\section{Ablation Studies}
\label{sec:ablations}

In this section, we conduct extensive ablation studies to study key design choices in FS-OPSD, including (1) the effect of supervision sources, (2) comparison of distillation objectives, and (3) sensitivity to hyperparameters. 

\subsection{Effect of Supervision Sources}
\label{sec:source-ablations}
A key design choice in FS-OPSD is to use different supervision sources at fork and lock states.
To examine state-dependent supervision, we compare FS-OPSD with four variants:

\begin{table}[!t]
\centering
\small
\setlength{\tabcolsep}{2pt}
\renewcommand{\arraystretch}{1.10}
\renewcommand{\tabularxcolumn}[1]{m{#1}}

\begin{tabularx}{\linewidth}{>{\raggedright\arraybackslash}m{0.28\linewidth}*{3}{>{\centering\arraybackslash}X}>{\centering\arraybackslash}c}
\filledtabletoprule{tableheader}
\rowcolor{tableheader}
\textbf{Method} &
\shortstack{\textbf{AIME}\\\textbf{2024}} &
\shortstack{\textbf{AIME}\\\textbf{2025}} &
\shortstack{\textbf{HMMT}\\\textbf{2025}} &
\textbf{Average} \\
\filledtablemidrule{tableheader}{tablebase}
\rowcolor{tablebase}
Fork-$q_z$ & 69.79 & 61.46 & 39.38 & 56.88\resultdown{4.51} \\
All-$q_0$ & 71.46 & 65.21 & 40.42 & 59.03\resultdown{2.36} \\
\rowcolor{tablebase}
Fork-Adaptive & 72.71 & 62.71 & 40.63 & 58.68\resultdown{2.71} \\
Random Routing & 73.33 & 61.88 & 36.25 & 57.15\resultdown{4.24} \\
\rowcolor{tableours}
\textbf{FS-OPSD} & \textbf{74.58} & \textbf{66.46} & \textbf{43.13} & \textbf{61.39} \\
\filledtablebottomrule{tableours}
\end{tabularx}
\caption{Supervision-source ablations on Qwen3-4B (avg@16, \%).
Bold marks column bests.}
\label{tab:routing-ablations}
\end{table}

\noindent\hangindent=1.5em (1) \emph{Fork-$q_z$}: replaces $q_0$ with $q_z$ only at fork states.

\noindent\hangindent=1.5em (2) \emph{All-$q_0$}: uses $q_0$ in all regimes.

\noindent\hangindent=1.5em (3) \emph{Fork-Adaptive}: uses $q_0$ at forks and $q_z$ at neutral and lock states.

\noindent\hangindent=1.5em (4) \emph{Random Routing}: shuffles regime labels within each sequence at fixed regime counts.

\begin{figure}[H]
    \centering
    \includegraphics[trim=0 3bp 0 3bp,clip,width=0.71\linewidth]{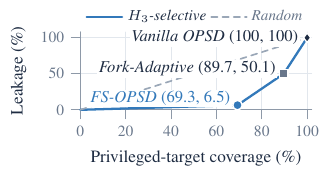}
    \caption{Privilege admission and leakage.}
    \label{fig:privilege-admission}
\end{figure}

All four variants score below FS-OPSD on average (Table~\ref{tab:routing-ablations}).
Random Routing reduces accuracy by 4.24 percentage points despite preserving per-sequence treatment counts.
Figure~\ref{fig:privilege-admission} provides a complementary diagnostic: lock-only privilege admission covers \(69.3\%\) of positions while admitting only \(6.5\%\) of all \(q_0\)--\(q_z\) top-1 disagreements.
These results support restricting privileged supervision to locks and aligning supervision and target reshaping with the student's state.

\subsection{Comparison of Distillation Objectives}
\label{sec:divergence-ablations}

\begin{table}[!htb]
\centering
\small
\setlength{\tabcolsep}{2pt}
\renewcommand{\arraystretch}{1.0}
\renewcommand{\tabularxcolumn}[1]{m{#1}}
\begin{tabularx}{\linewidth}{>{\raggedright\arraybackslash}m{0.28\linewidth}*{3}{>{\centering\arraybackslash}X}>{\centering\arraybackslash}c}
\filledtabletoprule{tableheader}
\rowcolor{tableheader}
\textbf{Objective} & \shortstack{\textbf{AIME}\\\textbf{2024}} & \shortstack{\textbf{AIME}\\\textbf{2025}} & \shortstack{\textbf{HMMT}\\\textbf{2025}} & \textbf{Average} \\
\filledtablemidrule{tableheader}{tablebase}
\rowcolor{tablebase}
forward KL & \textbf{75.21} & 62.08 & 42.92 & 60.07 \\
reverse KL & 74.58 & 64.58 & 42.29 & 60.48 \\
\rowcolor{tableours}
\textbf{JSD} & 74.58 & \textbf{66.46} & \textbf{43.13} & \textbf{61.39} \\
\filledtablebottomrule{tableours}
\end{tabularx}
\caption{Divergence configurations (avg@16, \%).
Bold marks the best score in each column.}
\label{tab:divergence-ablations}
\end{table}
Another design choice is the divergence used to measure the student--teacher gap.
We compare JSD, forward KL and reverse KL on Qwen3-4B in Table~\ref{tab:divergence-ablations}. 
All three reported objective configurations perform better than Base, suggesting that FS-OPSD's gains can extend across different distillation objectives.
Across all configurations, JSD performs best on average.
We therefore adopt JSD in all remaining experiments.

\subsection{Sensitivity to \texorpdfstring{$\tau_{\mathrm{lock}}$ and $T_f$}{tau\_lock and T\_f}}

\label{sec:hyperparameter-sensitivity}

\begin{table}[!htb]
\centering
\small
\setlength{\tabcolsep}{2pt}
\renewcommand{\arraystretch}{1.0}
\renewcommand{\tabularxcolumn}[1]{m{#1}}
\begin{tabularx}{\linewidth}{>{\raggedright\arraybackslash}m{0.28\linewidth}*{3}{>{\centering\arraybackslash}X}>{\centering\arraybackslash}c}
\filledtabletoprule{tableheader}
\rowcolor{tableheader}
\textbf{Setting} & \shortstack{\textbf{AIME}\\\textbf{2024}} & \shortstack{\textbf{AIME}\\\textbf{2025}} & \shortstack{\textbf{HMMT}\\\textbf{2025}} & \textbf{Average} \\
\filledtablemidrule{tableheader}{tablebase}
\rowcolor{tablebase}
\multicolumn{5}{l}{\emph{\(\tau_{\mathrm{lock}}\), with \(T_f=1.5\)}} \\
0.18 & 73.54 & 64.58 & 42.92 & 60.35\resultdown{1.04} \\
0.20 & 74.17 & 65.63 & 40.63 & 60.14\resultdown{1.25} \\
\rowcolor{tableours}
\textbf{0.22 (default)} & \textbf{74.58} & \textbf{66.46} & \textbf{43.13} & \textbf{61.39} \\
0.24 & \textbf{74.58} & 63.33 & 42.92 & 60.28\resultdown{1.11} \\
0.26 & 74.38 & 65.00 & 40.63 & 60.00\resultdown{1.39} \\
\filledtablemidrule{white}{tablebase}
\rowcolor{tablebase}
\multicolumn{5}{l}{\emph{Fork temperature \(T_f\), with \(\tau_{\mathrm{lock}}=0.22\)}} \\
1.0 & 71.25 & 64.17 & 42.08 & 59.17\resultdown{2.22} \\
\rowcolor{tableours}
\textbf{1.5 (default)} & \textbf{74.58} & \textbf{66.46} & \textbf{43.13} & \textbf{61.39} \\
1.8 & 73.33 & 66.25 & 42.08 & 60.56\resultdown{0.83} \\
\filledtablebottomrule{white}
\end{tabularx}
\caption{Hyperparameter sensitivity (avg@16, \%).
Bold marks the best score.}
\label{tab:hyperparameter-sensitivity}
\end{table}
Table~\ref{tab:hyperparameter-sensitivity} varies \(\tau_{\mathrm{lock}}\) with \(T_f=1.5\), and varies \(T_f\) with \(\tau_{\mathrm{lock}}=0.22\).
All variants use \(\tau_{\mathrm{fork}}=0.75\), default source-selection rule and JSD objective.

Consistent with our derivation in Appendix~\ref{app:lock-threshold},
\(\tau_{\mathrm{lock}}=0.22\) achieves the highest average accuracy among tested settings (Table~\ref{tab:hyperparameter-sensitivity}).
It also minimizes the calibration residual across all three trace pools in Figure~\ref{fig:lock-calibration}.
This agreement in derivation,  calibration and performance supports our choice.

\(T_f\).
The unsoftened target underperforms on all three benchmarks, indicating retaining $q_0$ at forks alone does not recover the full method's benefit.
Softening narrows preference gaps without changing candidate ranking, consistent with the intended role of maintaining competition among candidates.

\section{Conclusion}
\label{sec:conclusion}

We introduced Fork-Sensitive On-Policy Self-Distillation (FS-OPSD), a framework that adapts privileged supervision to the uncertainty of current reasoning state.
Our analysis reveals that solution conditioning frequently replaces solution-free teacher's preferred continuation at high-entropy forks, but usually preserves it at low-entropy locks.
Motivated by this, FS-OPSD combines state-dependent source selection with target reshaping to maintain competition among candidate continuations at forks while retaining privileged guidance at locks.
Experiments across five thinking models and three mathematical reasoning benchmarks show consistent improvements over vanilla OPSD and all five base models.
These findings suggest that knowing when to withhold privileged information is an important part of effective self-distillation for thinking models.

\section*{Limitations}

Due to computational constraints, our experiments are limited to models ranging from 4B to 9B parameters.
Although FS-OPSD consistently improves average performance across all five models from three model families, its effectiveness at larger scales remains to be investigated.

\bibliography{custom}

\clearpage
\appendix
\counterwithin{equation}{section}
\counterwithin{table}{section}

\section{Reproducibility Statement}

To facilitate reproducibility, Section~\ref{sec:method} and
Algorithm~\ref{alg:fs-opsd} describe the FS-OPSD method and training
procedure.
Section~\ref{sec:experimental-setup} identifies the models and dataset
sources used in our experiments.
Appendix~\ref{sec:experimental-details} provides the training
hyperparameters, random seed, hardware configuration, prompt
construction, and evaluation and answer-scoring protocols.
The derivations underlying the state thresholds and target reshaping
are provided in Appendices~\ref{app:fork-threshold},
\ref{app:lock-threshold}, and \ref{sec:target-reshaping-properties}.
And our code is available at {\def\UrlBreaks{\do\/}\url{https://github.com/Glorylove7/FS-OPSD-release}}.

\subsection*{AI use statement}
In this work, we used generative AI tools to assist in the writing of mathematical proofs.
Additionally, we used generative AI tools to modify scientific figures, create and edit software code, search for and retrieve information, edit the manuscript to improve readability, and format references.
We take responsibility for the final content of this work, including text, claims, and artifacts produced with the aid of generative AI.

\section{A Matched-Prefix Illustration of Solution-Conditioned Reasoning}
\label{app:matched-prefix-case}

We extend the fixed-prefix diagnostic with a qualitative comparison of continuations.
From the 60 Qwen3-4B trajectories analyzed in Section 3.2, we select ten fork states where solution conditioning changes the top-ranked token. We select these states before generating the continuations.
The example below is selected for illustration and does not estimate the prevalence or usefulness of either behavior.

\paragraph{Shared prefix and local preferences.}
The problem asks for the minimum of
\[
M(x)=\sqrt{x^2-10x+26}+\sqrt{x^2-18x+85}.
\]
After completing the square, the shared prefix ends with:
\begin{quote}
\small
``So, if I have two such terms, then M(x) is the sum of distances from (x, 0) to (5, 1) and to (9, 2). Is that right?''
\end{quote}
At this state, after 442 generated tokens, the scoring gives \(H_3(q_0)=0.9083\) nats, above \(0.75\).
The unprivileged continuation begins ``Wait, let me check,'' whereas the privileged continuation begins ``Yes, because''.
Table~\ref{tab:matched-prefix-case} reports the corresponding next-token probabilities.

\begin{table}[ht]
\centering
\small
\setlength{\tabcolsep}{3pt}
\begin{tabularx}{\linewidth}{Xrr}
\filledtabletoprule{tableheader}
\rowcolor{tableheader}
Candidate & \(q_0\), problem only & \(q_z\), full reference \\
\filledtablemidrule{tableheader}{tablebase}
\rowcolor{tablebase}
\texttt{Wait} & 63.419\% & 0.090\% \\
\texttt{Yes} & 18.170\% & 99.207\% \\
\rowcolor{tablebase}
\texttt{Let} & 18.170\% & 0.020\% \\
\filledtablebottomrule{tablebase}
\end{tabularx}
\caption{Next-token probabilities at the shared prefix in the continuation run, before target reshaping and without renormalizing over the displayed candidates.}
\label{tab:matched-prefix-case}
\end{table}

\paragraph{Different uses of verification.}
Both continuations apply geometric reflection, obtain a minimum value of 5, and proceed to check it with calculus.
The unprivileged continuation starts deriving the stationarity condition:
\begin{quote}
\small
``But let me check with calculus to make sure. Maybe I can take the derivative of M(x) and find its minimum.''
\end{quote}
The privileged continuation instead introduces a candidate minimizer when checking that condition:
\begin{quote}
\small
``However, since we know from the geometric approach that the minimum occurs at x = 19/3, let me check if that satisfies the equation.''
\end{quote}
The value \(19/3\) is derived in the supplied reference solution but has not been derived in the shared prefix or the preceding privileged continuation.
Thus, the visible difference concerns constructing a candidate versus checking a candidate available in the reference; privileged access does not eliminate verification in this example.
The later excerpts come from different continuation positions, while the probabilities in Table~\ref{tab:matched-prefix-case} refer only to the initial shared state.
Both continuations reach the length limit, so this comparison supports an illustration of conditional reasoning preferences, without establishing a correctness advantage or the downstream value of retaining \(q_0\).

\section[Theoretical Derivation for tau\_fork and tau\_lock]{Theoretical Derivation for \(\tau_{\mathrm{fork}}\) and \(\tau_{\mathrm{lock}}\)}

In this section, we give a theoretical derivation for values that can distinguish fork and lock states (namely \(\tau_{\mathrm{fork}}\) and \(\tau_{\mathrm{lock}}\)) used in FS-OPSD.

\subsection{Fork}
\label{app:fork-threshold}

For completeness, we derive the effective-candidate interpretation used by both values.
Fix a state \(s_t\), and let \(v_{(1)},v_{(2)},v_{(3)}\) be the three highest-probability tokens under \(q_0(\cdot\mid s_t)\), with
\(p_{(1)}\ge p_{(2)}\ge p_{(3)}\) and \(p_{(i)}=q_0(v_{(i)}\mid s_t)\).
Let \(S_3=\sum_{i=1}^{3}p_{(i)}\) be their total mass and define the renormalized top-three distribution
\begin{equation}
    q_i=\frac{p_{(i)}}{S_3},
    \quad i\in\{1,2,3\},
    \quad \sum_{i=1}^{3}q_i=1.
    \label{eq:appendix-top3-normalization}
\end{equation}
Thus, the entropy below is computed on the selected top-three set rather than on the full vocabulary.  We write
\begin{equation}
    H_3(q)=-\sum_{i=1}^{3}q_i\ln q_i,
    \quad 0\le H_3(q)\le\ln 3,
    \label{eq:appendix-top3-entropy}
\end{equation}
where the logarithm is natural.  In this appendix, \(H_3(q_0)\) denotes this quantity for the top-three distribution induced by \(q_0\).

To interpret this entropy as a number of candidates, consider a uniform distribution \(U_m\) over \(m\) equiprobable candidates.  Its entropy is
\begin{equation}
    H(U_m)=-\sum_{j=1}^{m}\frac{1}{m}\ln\frac{1}{m}=\ln m.
    \label{eq:uniform-candidate-entropy}
\end{equation}
We define the effective number of candidates as the possibly non-integer size of an equiprobable distribution with the same entropy as \(q\).  Equating its entropy with \(H_3(q)\) gives
\begin{equation}
    \ln N_{\mathrm{eff}}(q)=H_3(q),
    \quad
    N_{\mathrm{eff}}(q)=\exp\!\left(H_3(q)\right).
    \label{eq:effective-candidate-number}
\end{equation}
For a generic finite distribution \(u\), we use the analogous notation \(N_{\mathrm{eff}}(u)=\exp(H(u))\).
For example, a distribution with \(H_3(q)=\ln 2\) has the same entropy as two equally likely candidates, even though its three probabilities need not be exactly \((1/2,1/2,0)\).

This effective number is multiplicative under independent composition, which gives it a useful consistency property.  Let \(q=(q_i)_{i=1}^{m}\) and \(r=(r_j)_{j=1}^{n}\) be two independent distributions, and let their product distribution be \((q\otimes r)_{ij}=q_i r_j\).  Then
\begin{align}
    H(q\otimes r)
    &=-\sum_{i,j}q_i r_j\ln(q_i r_j) \notag\\
    &=-\sum_{i,j}q_i r_j\bigl(\ln q_i+\ln r_j\bigr) \notag\\
    &= -\sum_i q_i\ln q_i-\sum_j r_j\ln r_j \notag\\
    &=H(q)+H(r),
    \label{eq:independent-entropy-additivity}\\
    N_{\mathrm{eff}}(q\otimes r)
    &=\exp\!\left(H(q\otimes r)\right) \notag\\
    &=\exp\!\left(H(q)\right)\exp\!\left(H(r)\right) \notag\\
    &=N_{\mathrm{eff}}(q)N_{\mathrm{eff}}(r).
    \label{eq:independent-effective-number}
\end{align}
The product identity is an interpretation under independent composition; it does not assume that successive tokens in a reasoning trajectory are independent.

The same entropy can also be related explicitly to the top-1 probability.  Write \(q_1=p\), \(q_2=a\), and \(q_3=b\), so that \(a+b=1-p\).  When \(p<1\), define the conditional split within the remaining two candidates by
\begin{equation}
    \begin{aligned}
        r&=\frac{a}{1-p}, & 1-r&=\frac{b}{1-p},\\
        a&=(1-p)r, & b&=(1-p)(1-r).
    \end{aligned}
    \label{eq:top3-residual-split}
\end{equation}
Using the binary entropy \(h_{\mathrm b}(u)=-u\ln u-(1-u)\ln(1-u)\), we obtain
\begin{align}
    H_3(q)
    &=-p\ln p-(1-p)r\ln\bigl((1-p)r\bigr) \notag\\
    &\quad -(1-p)(1-r)\ln\bigl((1-p)(1-r)\bigr) \notag\\
    &=\underbrace{-p\ln p-(1-p)\ln(1-p)}_{h_{\mathrm b}(p)} \notag\\
    &\quad +(1-p)\underbrace{\bigl[-r\ln r-(1-r)\ln(1-r)\bigr]}_{h_{\mathrm b}(r)} \notag\\
    &=h_{\mathrm b}(p)+(1-p)h_{\mathrm b}(r).
    \label{eq:top3-entropy-top1-decomposition}
\end{align}
The case \(p=1\) follows by continuity, with the second term equal to zero.  Since \(0\le h_{\mathrm b}(r)\le\ln 2\), this decomposition yields the bounds
\begin{equation}
    h_{\mathrm b}(p)\le H_3(q)\le h_{\mathrm b}(p)+(1-p)\ln 2.
    \label{eq:top3-entropy-top1-bounds}
\end{equation}
Thus, top-1 concentration controls the binary part of the uncertainty, while the remaining term records how evenly the residual mass is divided between the second- and third-ranked candidates.

The fork requirement is that there be more than two effective candidates.  From Equation~\ref{eq:effective-candidate-number}, this is
\begin{equation}
    N_{\mathrm{eff}}(q)>2
    \;\Longleftrightarrow\;
    H_3(q)>\ln 2\approx0.693.
    \label{eq:fork-effective-candidate-boundary}
\end{equation}
We choose \(\tau_{\mathrm{fork}}=0.75\), a fixed operating point slightly above this boundary.
Every state satisfying \(H_3(q_0)\ge0.75\) then has
\(N_{\mathrm{eff}}(q_0)\ge\exp(0.75)\approx2.117>2\).

\subsection{Lock}
\label{app:lock-threshold}
We expand the proof sketch in Section~\ref{sec:regime-aware-selection} by connecting candidate dominance to the entropy bounds in Equation~\ref{eq:top3-entropy-top1-bounds}.
Within the renormalized top-three distribution, compare the leading candidate \(v_{(1)}\) with the composite alternative \(\{v_{(2)},v_{(3)}\}\).
Their model probability ratio is \(p/(1-p)\), giving the log-odds measure
\begin{equation}
    W(q) = \ln\frac{p}{1 - p} = \operatorname{logit}(p).
    \label{eq:lock-evidence-weight}
\end{equation}
In Bayesian hypothesis testing, posterior odds equal the Bayes factor only when the two hypotheses have equal prior odds \citep{jeffreys1961theory,kass1995bayes}.
The modified evidence scale of \citet{kass1995bayes} places the boundary for strong evidence at \(2\ln B=6\).
We use this scale to motivate the model-concentration criterion \(W(q)\ge3\), corresponding to odds of at least \(e^3\approx20.086\), without assuming that token probabilities are calibrated Bayesian posterior probabilities.
Inverting the logit function gives the critical leading probability:
\begin{equation}
    p^* = \sigma(3.0) = \frac{1}{1 + e^{-3}} = \frac{e^3}{1 + e^3} \approx 0.9526,
    \label{eq:lock-critical-probability}
\end{equation}
with residual probability mass \(1 - p^* = \frac{1}{1 + e^3} \approx 0.0474\).
The leading-token binary entropy evaluated at this critical probability is
\begin{equation}
    \begin{aligned}
        h_{\mathrm{b}}(p^*) &= - p^* \ln p^* - (1 - p^*) \ln(1 - p^*)\\
            &= \ln\bigl(1 + e^{-3}\bigr) + 3(1 - p^*)\\
            &\approx 0.1909.
    \end{aligned}
    \label{eq:lock-critical-binary-entropy}
\end{equation}
For fixed \(p\), the upper bound in Equation~\ref{eq:top3-entropy-top1-bounds} is attained when the two residual probabilities are equal.
Let \(f(p)=h_{\mathrm b}(p)+(1-p)\ln2\).
Its derivative is \(f'(p)=\ln[(1-p)/(2p)]<0\) for \(p>1/3\), so the local entropy under the dominance condition \(p\ge p^*\) satisfies
\begin{equation}
    \begin{aligned}
        H_3(q) &\le h_{\mathrm{b}}(p^*) + (1 - p^*)\ln 2\\
               &\approx 0.1909 + 0.0474 \ln 2 \approx 0.2237.
    \end{aligned}
    \label{eq:lock-entropy-upper-bound}
\end{equation}
This derivation supplies an entropy-scale reference of \(0.2237\), close to the operating threshold \(\tau_{\mathrm{lock}}=0.22\).
The implication is one-way: \(p\ge p^*\) implies the entropy upper bound, but \(H_3(q_0)\le0.22\) does not by itself guarantee odds exceeding \(20{:}1\), because the residual mass can be distributed unequally.
The selected log-odds criterion therefore motivates the threshold's scale rather than uniquely determining an optimal gate.
We set the operating value using the empirical change-point minimum \(\tau=0.22\) of \(S(\tau)\) in Equation~\ref{eq:lock-calibration-sse} across all three rollout pools in Figure~\ref{fig:lock-calibration}.

\section{Local Properties of Target Reshaping}
\label{sec:target-reshaping-properties}

The distinction between retained support and relative weights within that support follows the analysis of SSD by \citet[Appendix~B.2--B.4]{zhang2026embarrassingly}.
Here we specialize the temperature calculation to the selected FS-OPSD source and derive the corresponding local tail-suppression gradient for symmetric JSD.

\paragraph{Temperature within the retained set.}
Fix a student-visited prefix and write \(q=q_t^{\mathrm{src}}\), with \(q(v)>0\) for all vocabulary tokens.
For any \(\tau>0\), the map \(q(v)\mapsto q(v)^{1/\tau}\) preserves rankings, so \(\mathcal{K}=\operatorname{TopK}(q,k)\) is independent of temperature when ties are broken by a fixed rule.
Let \(Z(\tau)=\sum_{u\in\mathcal{K}}q(u)^{1/\tau}\) and define \(q_\tau(v)=q(v)^{1/\tau}/Z(\tau)\) on \(\mathcal{K}\), with zero probability outside it.
For \(u,v\in\mathcal{K}\), the log-probability ratio is \(\log[q_\tau(u)/q_\tau(v)]=\tau^{-1}\log[q(u)/q(v)]\).
Thus, increasing temperature reduces preference gaps within the same retained set.
Its entropy satisfies
\begin{equation}
    \frac{\mathrm{d}}{\mathrm{d}\tau}H(q_\tau)
    =\frac{\operatorname{Var}_{v\sim q_\tau}[\log q(v)]}{\tau^3}
    \ge 0.
    \label{eq:retained-entropy-temperature}
\end{equation}
To obtain this identity, write \(L(v)=\log q(v)\).
Differentiation gives \(\partial_\tau q_\tau(v)=q_\tau(v)(\mathbb{E}_{q_\tau}[L]-L(v))/\tau^2\); substituting this into \(H(q_\tau)=\log Z(\tau)-\mathbb{E}_{q_\tau}[L]/\tau\) yields Equation~\ref{eq:retained-entropy-temperature}.
In particular, \(H(q_{T_f})\ge H(q_1)\) for \(T_f>1\), with strict inequality unless \(q\) is uniform on \(\mathcal{K}\).
Fork softening therefore increases entropy relative to the unit-temperature target on the retained set while keeping the excluded tail at zero target mass.

\paragraph{Tail suppression under JSD.}
At the same fixed prefix, write the student distribution as \(p=\operatorname{softmax}(\ell)\), the stop-gradient target as \(Q=q_t^\star\), and their mixture as \(m=(p+Q)/2\).
Treat \(\ell\) as a vector of independent local logits.
Differentiating the symmetric JSD gives \(\partial\operatorname{JSD}(Q\|p)/\partial p(v)=\tfrac12\log[p(v)/m(v)]\).
The softmax chain rule subtracts its \(p\)-weighted mean, \(\tfrac12\operatorname{KL}(p\|m)\).
For an excluded token \(v\notin\mathcal{K}\), we have \(Q(v)=0\) and \(p(v)/m(v)=2\), giving
\begin{equation}
    \begin{aligned}
        &\frac{\partial\operatorname{JSD}(Q\|p)}{\partial\ell(v)}\\
        &=\frac{p(v)}{2}
        \left[\log 2-\operatorname{KL}(p\|m)\right]
        >0,\; v\notin\mathcal{K}.
    \end{aligned}
    \label{eq:jsd-excluded-token-gradient}
\end{equation}
For finite student logits, \(p(v)>0\) everywhere.
Since \(m(v)\ge p(v)/2\), with strict inequality on the nonempty retained set, \(\operatorname{KL}(p\|m)<\log 2\).
Equation~\ref{eq:jsd-excluded-token-gradient} therefore shows that a gradient-descent step in the local logits lowers every excluded-token logit.
Together, these properties explain how the FS-OPSD target combines more balanced fork candidates with local suppression of the discarded tail.

\section{Additional Experimental Details}
\label{sec:experimental-details}

\paragraph{Training data and information access.}
For the five-model comparison of vanilla OPSD and FS-OPSD, we use a fixed 15,000-example subset of \texttt{Openthoughts\_\allowbreak math\_\allowbreak filtered\_\allowbreak 30K}, consisting of mathematics problems paired with worked solutions.
We take the first 15,000 entries in the source data order and shuffle this subset with seed 42 before training.
At each update, the current student generates a fresh reasoning trajectory conditioned on the problem.
The self-teacher is initialized from the same checkpoint as the student and remains frozen throughout training.
For FS-OPSD, the two teacher conditions score the same student-generated prefixes: \(q_0\) receives the problem and prefix, while \(q_z\) additionally receives the worked solution.
The Base configuration is evaluated without additional training.

\paragraph{Training settings.}
Table~\ref{tab:training-settings} summarizes the shared training configuration.
OPSD and FS-OPSD use symmetric JSD with equal mixture weights \(\alpha=0.5\); teacher targets are stop-gradient, and only the student is updated.

\begin{table}[!t]
\centering
\small
\setlength{\tabcolsep}{2pt}
\begin{tabularx}{\linewidth}{>{\raggedright\arraybackslash}X>{\raggedright\arraybackslash}p{0.33\linewidth}}
\filledtabletoprule{tableheader}
\rowcolor{tableheader}
\textbf{Setting} & \textbf{Value} \\
\filledtablemidrule{tableheader}{tablebase}
\rowcolor{tablebase}
Training examples & 15,000 \\
Training epochs & 1 \\
\rowcolor{tablebase}
Optimizer updates (four main models) & 234 \\
Per-device batch size & 1 \\
\rowcolor{tablebase}
Gradient accumulation steps & 16 \\
Effective batch size & \(4\times1\times16=64\) \\
\rowcolor{tablebase}
Maximum training prompt length & 25,000 tokens \\
Maximum training completion length & 4,096 tokens \\
\rowcolor{tablebase}
Default learning rate & \(5\times10^{-6}\) \\
Learning rate for Qwen3-8B & \(2\times10^{-6}\) \\
\rowcolor{tablebase}
Optimizer & Fused AdamW \\
Adam betas / epsilon & \((0.9,0.999)\) / \(10^{-8}\) \\
\rowcolor{tablebase}
Weight decay & 0 \\
Learning-rate schedule & Cosine \\
\rowcolor{tablebase}
Warmup ratio & 0.03 \\
Maximum gradient norm & 1.0 \\
\rowcolor{tablebase}
Rollouts per problem per update & 1 \\
Rollout temperature / top-\(k\) / top-\(p\) & 1.0 / 50 / 1.0 \\
\rowcolor{tablebase}
Training seed & 42 \\
Precision & bfloat16 \\
\rowcolor{tablebase}
Gradient checkpointing & Enabled \\
Hardware & Four NVIDIA H100~GPUs \\
\filledtablebottomrule{white}
\end{tabularx}
\caption{Training settings. The learning rate for Qwen3-8B is the stated exception to the default.}
\label{tab:training-settings}
\end{table}

\begin{table}[!t]
\centering
\small
\setlength{\tabcolsep}{3pt}
\renewcommand{\arraystretch}{1.10}
\begin{tabularx}{\linewidth}{l>{\centering\arraybackslash}Xcc}
\filledtabletoprule{tableheader}
\rowcolor{tableheader}
\textbf{Regime} & \textbf{Entropy range} & \textbf{Source} & \textbf{Temperature} \\
\filledtablemidrule{tableheader}{tablebase}
\rowcolor{tablebase}
Fork & \(H_3(q_0)\ge 0.75\) & \(q_0\) & 1.5 \\
Neutral & \(0.22<H_3(q_0)<0.75\) & \(q_0\) & 1 \\
\rowcolor{tablebase}
Lock & \(H_3(q_0)\le 0.22\) & \(q_z\) & 1 \\
\filledtablebottomrule{tablebase}
\end{tabularx}
\caption{FS-OPSD target settings. The entropy range, target temperatures are fixed across models.}
\label{tab:target-settings}
\end{table}

\paragraph{FS-OPSD targets.}
Table~\ref{tab:target-settings} collects entropy range, target sources, and target temperatures.
The regime statistic \(H_3(q_0)\) is computed after renormalizing the three leading \(q_0\) probabilities, using natural logarithms.
After applying the listed target temperature, FS-OPSD retains the top \(k=20\) tokens and renormalizes in every regime.
These temperatures reshape the teacher distribution during distillation; evaluation sampling uses the settings given below.

\paragraph{Routing comparisons.}
Vanilla OPSD uses unreshaped \(q_z\) throughout.
All-\(q_0\) retains FS-OPSD's partition, temperatures, top-\(k\) truncation, and JSD, but uses \(q_0\) in every regime.
Fork-Adaptive uses \(q_0\) at forks and \(q_z\) elsewhere.
Random Routing permutes treatment labels across valid positions within each sequence, preserving their counts, sources, and reshaping assignments.

\paragraph{Evaluation and aggregation.}
All models are evaluated in thinking mode on AIME~2024, AIME~2025, and HMMT~2025, with 30 problems per benchmark.
We generate 16 responses per problem with vLLM \citep{kwon2023pagedattention}, using temperature \(0.6\) and top-\(p=0.95\).
We limit each response to 31,744 tokens for \mbox{GLM-Z1-9B-0414} and 38,912 tokens for the other four models.
Evaluation uses four single-GPU shards with top-\(k\) filtering disabled.
Let \(c_i\in\{0,\ldots,16\}\) be the number of correct responses for problem \(i\).
The reported percentage-valued avg@16 is
\[
    \mathrm{avg@16}
    =\frac{100}{30}\sum_{i=1}^{30}\frac{c_i}{16}.
\]
Each benchmark therefore contains 480 evaluated responses per model--method configuration.
The \emph{Average} column in the result tables is the unweighted mean of the three benchmark scores.

\paragraph{Training prompts and context construction.}
Each training example supplies a problem and a worked solution.
The problem text ends with \texttt{Return your final response within \textbackslash boxed\{\}.}
The student and \(q_0\) receive this problem text as a single user message.
For \(q_z\), the user message is constructed with the following template, where \texttt{\{problem\}} includes that instruction and \texttt{\{solution\}} is the supplied worked solution:
\begin{Verbatim}[fontsize=\small,breaklines,breaksymbolleft={},samepage]
{problem}

This is an example for a response to the question:
{solution}

Now answer with a response of your own, including the thinking process.
\end{Verbatim}
Both conditions use the checkpoint's native chat template with an assistant-generation prompt.
We add no system message or extra thinking prefix.
Each formatted training prompt is left-truncated to at most 25,000 tokens before the student-generated completion tokens are appended.
The worked solution is subject to this combined prompt limit, without a separate solution-length cap.
The two teacher conditions receive exactly the same completion tokens, so their scores correspond to the same student prefix despite their different prompt lengths.

\paragraph{Training implementation.}
We fine-tune all student parameters using bfloat16 computation, fully sharded data parallelism with full sharding and automatic module wrapping, and gradient checkpointing.
The teacher remains frozen, with synchronization and exponential-moving-average updates disabled; no auxiliary KL-to-reference penalty is applied.
Distillation divergences are evaluated over the full vocabulary, using token chunks to reduce memory consumption.
Padding and the first three completion tokens are excluded from the distillation loss.
Completions that reach the training length limit remain in the loss on their otherwise valid positions.
For the forward- and reverse-KL ablations, we smooth the final target as \(q_{t,\epsilon}^{\star}(v)=(1-\epsilon)q_t^{\star}(v)+\epsilon/|\mathcal V|\) with \(\epsilon=10^{-4}\), ensuring finite reverse KL after top-\(k\) truncation, whereas JSD uses no uniform target smoothing.

\paragraph{Rollout generation and importance correction.}
Training uses colocated vLLM engines with one engine per GPU, tensor parallel size 1, and engine seeds 0, 1, 2, and 3.
We enable vLLM importance-sampling correction with an upper cap of 2.0.
For each generated token, we compute the ratio of its probability under the trainer's pre-update student to its probability reported by the vLLM sampler and clip this ratio at 2.0.
The clipped ratios are averaged over the completion positions included in the loss, and this sequence-level weight multiplies the sequence's mean token-wise distillation loss.

\paragraph{Evaluation prompts.}
Each benchmark problem is supplied as a single user message using the evaluated checkpoint's native chat template and assistant-generation prompt.
For AIME~2024 and AIME~2025, the stored problem text includes the instruction \texttt{Please reason step by step, and put your final answer within \textbackslash boxed\{\}.}
HMMT~2025 uses the stored problem statement without this appended instruction.
Evaluation enables thinking for Qwen3.
The DeepSeek-R1-Distill chat templates supply their native \texttt{<think>} opening; we do not append an additional reasoning marker.
Generation uses vLLM with the sampling settings reported above.

\paragraph{Answer extraction and scoring.}
We use a rule-based mathematical answer extractor and equivalence checker adapted from RLVR-Decomposed.\footnote{\url{https://github.com/TianHongZXY/RLVR-Decomposed}}
The extractor first takes the last boxed answer in the generated response.
If no boxed answer is present, it looks for the text after the last occurrence of \texttt{the answer is}, falling back to the last numeric string when that phrase is absent.
The extracted text is restricted to its first line and normalized for whitespace and LaTeX formatting.
Correctness is determined by normalized string matching, numerical comparison with relative tolerance \(10^{-4}\) and the checker's percentage-equivalence handling, or symbolic equivalence using SymPy.
The final symbolic-equivalence check has a one-second timeout; unsuccessful extraction or equivalence checks are scored as incorrect.
For HMMT, reference answers are normalized directly from their supplied LaTeX, and comma-separated multiple answers are compared by one-to-one matching without regard to order.

\twocolumn[{
\section{Additional Results}
\label{sec:additional-results}

\begin{minipage}{\textwidth}
\captionsetup{type=table}
\centering
\setlength{\tabcolsep}{4pt}
\renewcommand{\arraystretch}{1.2}
\begin{tabularx}{\textwidth}{X*{6}{c}}
\filledtabletoprule{tableheader}
\rowcolor{tableheader}
\centering\textbf{Method} & \textbf{AIME 2024} & \textbf{AIME 2025} & \textbf{HMMT 2025} &
\textbf{Average} & \textbf{vs.\ Base (pp)} & \textbf{Time (min)} \\
\filledtablemidrule{tableheader}{tablebase}
\rowcolor{tablebase}
Base & 72.08 & 64.38 & 42.50 & 59.65 & --- & --- \\
Vanilla OPSD & 67.92 & 55.42 & 36.04 & 53.13 & \(-6.52\) & 229 \\
\rowcolor{tablebase}
AD-OPSD & 69.58 & 61.04 & 38.13 & 56.25 & \(-3.40\) & 243 \\
Purified OPSD & 73.96 & \textbf{67.29} & 42.50 & 61.25 & \(+1.60\) & 272 \\
\rowcolor{tableours}
\textbf{FS-OPSD} & \textbf{74.58} & 66.46 & \textbf{43.13} & \textbf{61.39} & \(\mathbf{+1.74}\) & 249 \\
\filledtablebottomrule{tableours}
\end{tabularx}
\caption{Math accuracy (avg@16, \%) and wall-clock training time on \mbox{Qwen3-4B}. Changes from Base are in percentage points (pp). Training times may vary with hardware and implementation.}
\label{tab:variant-cost}
\end{minipage}
\par\vspace{\textfloatsep}
}]

\subsection{Comparison with Other OPSD Variants}
\label{sec:opsd-variants}

We compare three ways of limiting the influence of the reference solution on \mbox{Qwen3-4B}.
FS-OPSD uses solution-conditioned targets only at lock states.
We reimplemented Purified OPSD \citep{shen2026purified}, which adjusts the privileged target using a reference-only teacher, and AD-OPSD \citep{peng2026thinkingcollapse}, which blends it with a frozen base prior.

AD-OPSD recovered about half of the average accuracy loss under vanilla OPSD but remained below Base on all three benchmarks (Table~\ref{tab:variant-cost}).
With six additional minutes of training, FS-OPSD outperformed AD-OPSD by 5.14 percentage points on average.

FS-OPSD and Purified OPSD both surpassed Base on AIME~2024 and AIME~2025. On HMMT~2025, FS-OPSD scored 43.13\%, while Purified OPSD and Base tied at 42.50\%.
FS-OPSD's gains over Purified OPSD on AIME~2024 and HMMT~2025 largely offset its deficit on AIME~2025.
The two methods thus achieved similar average accuracy (61.39\% vs.\ 61.25\%), with FS-OPSD taking 23 fewer minutes to train (8.5\% less time).

\newpage
\subsection{Scientific Reasoning}
\label{sec:science}

\paragraph{Training.}
Does FS-OPSD retain its advantage over vanilla OPSD when the training data include science problems?
We train vanilla OPSD and FS-OPSD separately from the original Qwen3-4B checkpoint and evaluate that checkpoint directly as Base.
Both runs use the same 10,000 examples from the TextbookReasoning subset of MegaScience \citep{fan2026megascience}, comprising 4,000 physics, 2,500 chemistry, 2,500 mathematics, and 1,000 biology examples.

\paragraph{Evaluation.}
We enable thinking mode and allow up to 32,768 generated tokens per response.
For each of the 198 GPQA-Diamond questions \citep{rein2024gpqa}, we sample 16 responses at temperature \(0.6\) and top-\(p=0.95\).
We use greedy decoding for MMLU-Pro \citep{wang2024mmlupro} and UGPhysics \citep{xu2025ugphysics}.
We report MMLU-Pro mathematics separately (1,351 questions).
For the science score, we pool the physics, chemistry, and biology questions (1,299, 1,132, and 717, respectively), giving each question equal weight.
For both multiple-choice benchmarks, we score the final boxed option letter.
We use the official automatic grader for all 5,520 English UGPhysics questions.

\paragraph{Results.}
Vanilla OPSD falls below Base on all four evaluations (Table~\ref{tab:science}).
FS-OPSD improves over vanilla OPSD by 5.69 percentage points on average, with the largest gains on UGPhysics (10.00 points) and the pooled MMLU-Pro science questions (8.22 points).

\end{document}